\PassOptionsToPackage{unicode}{hyperref}
\PassOptionsToPackage{hyphens}{url}
\PassOptionsToPackage{dvipsnames,svgnames,x11names}{xcolor}
\documentclass[
  american,
  11pt,
  a4paper,
]{article}
\usepackage{xcolor}
\usepackage[margin=1in]{geometry}
\usepackage{amsmath,amssymb}
\usepackage{iftex}
\ifPDFTeX
  \usepackage[T1]{fontenc}
  \usepackage[utf8]{inputenc}
  \usepackage{textcomp} 
\else 
  \usepackage{unicode-math} 
  \defaultfontfeatures{Scale=MatchLowercase}
  \defaultfontfeatures[\rmfamily]{Ligatures=TeX,Scale=1}
\fi
\usepackage{lmodern}
\ifPDFTeX\else
\fi
\IfFileExists{upquote.sty}{\usepackage{upquote}}{}
\IfFileExists{microtype.sty}{
  \usepackage[]{microtype}
  \UseMicrotypeSet[protrusion]{basicmath} 
}{}
\makeatletter
\@ifundefined{KOMAClassName}{
  \IfFileExists{parskip.sty}{%
    \usepackage{parskip}
  }{
    \setlength{\parindent}{0pt}
    \setlength{\parskip}{6pt plus 2pt minus 1pt}}
}{
  \KOMAoptions{parskip=half}}
\makeatother
\makeatletter
\ifx\paragraph\undefined\else
  \let\oldparagraph\paragraph
  \renewcommand{\paragraph}{
    \@ifstar
      \xxxParagraphStar
      \xxxParagraphNoStar
  }
  \newcommand{\xxxParagraphStar}[1]{\oldparagraph*{#1}\mbox{}}
  \newcommand{\xxxParagraphNoStar}[1]{\oldparagraph{#1}\mbox{}}
\fi
\ifx\subparagraph\undefined\else
  \let\oldsubparagraph\subparagraph
  \renewcommand{\subparagraph}{
    \@ifstar
      \xxxSubParagraphStar
      \xxxSubParagraphNoStar
  }
  \newcommand{\xxxSubParagraphStar}[1]{\oldsubparagraph*{#1}\mbox{}}
  \newcommand{\xxxSubParagraphNoStar}[1]{\oldsubparagraph{#1}\mbox{}}
\fi
\makeatother

\usepackage{longtable,booktabs,array}
\usepackage{calc} 
\usepackage{etoolbox}
\makeatletter
\patchcmd\longtable{\par}{\if@noskipsec\mbox{}\fi\par}{}{}
\makeatother
\IfFileExists{footnotehyper.sty}{\usepackage{footnotehyper}}{\usepackage{footnote}}
\makesavenoteenv{longtable}
\usepackage{graphicx}
\makeatletter
\newsavebox\pandoc@box
\newcommand*\pandocbounded[1]{
  \sbox\pandoc@box{#1}%
  \Gscale@div\@tempa{\textheight}{\dimexpr\ht\pandoc@box+\dp\pandoc@box\relax}%
  \Gscale@div\@tempb{\linewidth}{\wd\pandoc@box}%
  \ifdim\@tempb\p@<\@tempa\p@\let\@tempa\@tempb\fi
  \ifdim\@tempa\p@<\p@\scalebox{\@tempa}{\usebox\pandoc@box}%
  \else\usebox{\pandoc@box}%
  \fi%
}
\def\fps@figure{htbp}
\makeatother

\NewDocumentCommand\citeproctext{}{}
\NewDocumentCommand\citeproc{mm}{%
  \begingroup\def\citeproctext{#2}\cite{#1}\endgroup}
\makeatletter
 \let\@cite@ofmt\@firstofone
 \def\@biblabel#1{}
 \def\@cite#1#2{{#1\if@tempswa , #2\fi}}
\makeatother
\newlength{\cslhangindent}
\newlength{\csllabelwidth}
\newenvironment{CSLReferences}[2] 
 {\begin{list}{}{%
  \setlength{\itemindent}{0pt}
  \setlength{\leftmargin}{0pt}
  \setlength{\parsep}{0pt}
  \ifodd #1
   \setlength{\leftmargin}{\cslhangindent}
   \setlength{\itemindent}{-1\cslhangindent}
  \fi
  \setlength{\itemsep}{#2\baselineskip}}}
 {\end{list}}
\usepackage{calc}

\ifLuaTeX
\usepackage[bidi=basic,shorthands=off]{babel}
\else
\usepackage[bidi=default,shorthands=off]{babel}
\fi
\ifLuaTeX
  \usepackage{selnolig} 
\fi

\usepackage{fancyhdr}
\usepackage{needspace}
\usepackage{fvextra}
\RecustomVerbatimEnvironment{verbatim}{Verbatim}{breaklines,breaksymbolleft={},fontsize=\small}
\makeatletter
\renewcommand{\maketitle}{\thispagestyle{plain}
  {\noindent\raggedright\LARGE\sffamily\bfseries\@title\par}
  \vspace{10pt}
  {\noindent\raggedright\large Jinsong Chen\textsuperscript{1}, Yifan Deng\textsuperscript{1}, and Xingyu Chen\textsuperscript{2}\par}
  \vspace{4pt}
  {\noindent\raggedright\small\textsuperscript{1}Faculty of Education, The University of Hong Kong\\
  \textsuperscript{2}Department of Education, University of Oxford\par}
  \vspace{8pt}
  \begingroup\renewcommand{\thefootnote}{}\footnotetext{Corresponding author: Jinsong Chen
  (jinsong.chen@live.com). This preprint has not been peer reviewed.}\endgroup}
\makeatother
\makeatletter
\@ifpackageloaded{caption}{}{\usepackage{caption}}
\AtBeginDocument{%
\ifdefined\contentsname
  \renewcommand*\contentsname{Table of contents}
\else
  \newcommand\contentsname{Table of contents}
\fi
\ifdefined\listfigurename
  \renewcommand*\listfigurename{List of Figures}
\else
  \newcommand\listfigurename{List of Figures}
\fi
\ifdefined\listtablename
  \renewcommand*\listtablename{List of Tables}
\else
  \newcommand\listtablename{List of Tables}
\fi
\ifdefined\figurename
  \renewcommand*\figurename{Figure}
\else
  \newcommand\figurename{Figure}
\fi
\ifdefined\tablename
  \renewcommand*\tablename{Table}
\else
  \newcommand\tablename{Table}
\fi
}
\@ifpackageloaded{float}{}{\usepackage{float}}
\floatstyle{ruled}
\@ifundefined{c@chapter}{\newfloat{codelisting}{h}{lop}}{\newfloat{codelisting}{h}{lop}[chapter]}
\floatname{codelisting}{Listing}

\makeatother
\makeatletter
\@ifpackageloaded{caption}{}{\usepackage{caption}}
\@ifpackageloaded{subcaption}{}{\usepackage{subcaption}}
\makeatother
\usepackage{bookmark}
\IfFileExists{xurl.sty}{\usepackage{xurl}}{} 
\makeatletter
\@ifundefined{xmpquote}{}{}
\makeatother
\hypersetup{
  pdftitle={Core Literacies in the AI Age: A Curriculum Framework for Ages 6--13},
  pdfauthor={Jinsong Chen; Yifan Deng; Xingyu Chen},
  pdflang={en-US},
  colorlinks=true,
  linkcolor={NavyBlue},
  filecolor={Maroon},
  citecolor={Blue},
  urlcolor={NavyBlue},
  pdfcreator={LaTeX via pandoc}}

\title{Core Literacies in the AI Age: A Curriculum Framework for Ages
6--13}
\author{Jinsong Chen \and Yifan Deng \and Xingyu Chen}
\date{}
\begin{document}
\maketitle

\section{Abstract}\label{abstract}

A learning goal states what pupils should know and be able to do, on the
assumption that the work is the pupil's own. Generative artificial
intelligence (AI) weakens this assumption, because a summary,
explanation, calculation, or draft can now be supplied for almost any
school task. This article argues that a learning goal should therefore
state the intellectual work that pupils must undertake themselves, the
knowledge and evidence on which that work depends, and the support
available to them. Developing the capacity for justified judgment is a
central aim across the curriculum, grounded in understanding and
exercised in reasoning and in constructing and refining a response. A
conceptual curriculum framework for ages 6--13 is proposed, informed by
a purposive synthesis of developmental and classroom studies. It
comprises five core literacies (i.e., language and communication,
quantitative and data reasoning, scientific inquiry and explanation,
information and technology use, and social, ethical, and civic
judgment), three cognitive processes, and four age bands. A literacy is
defined by a recurring question and its own standard of evidence, which
places the framework between generic competences and disciplinary
knowledge. Support is distinguished by whether it gives access to a
task, supplies an input or cue, or supplies the intellectual work
itself, and 92 learning goals are proposed. The studies give direct
age-specific evidence mainly for information use and quantitative
reasoning, whereas the timing of independent mastery, the separability
of the literacies, and transfer across settings remain open.

\emph{Keywords:} curriculum design, core literacies, learning
progressions, artificial intelligence

\section{Introduction}\label{introduction}

A curriculum framework states what pupils are expected to learn,
typically as goals that name a body of knowledge and what pupils should
be able to do with it. Such goals are written on the assumption that the
work a pupil hands in was produced by the pupil, with whatever help the
teacher chose to give. Generative artificial intelligence (AI) weakens
this assumption, because a system can now produce a plausible summary,
calculation, explanation, or draft for almost any school task. This
article argues that a learning goal should therefore state the
intellectual work that pupils must undertake themselves, the knowledge
and evidence on which that work depends, and the support available to
them. Within that work, developing the capacity for justified judgment
(i.e., decisions that pupils can support with the evidence that the
question calls for, by showing or by explaining) is a central aim in
every literacy and at every age that the framework covers. Not every
goal calls for a judgment, however. Judgment rests on understanding, and
it is exercised chiefly in reasoning about conclusions and in
constructing and refining a response.

Help has always been part of schooling. A teacher reads a text aloud, a
textbook supplies a worked example, and a classmate checks a
calculation. Such help can give access to a task, supply an input or a
cue that the work needs, or supply the work itself, and what a
performance shows depends on which was given. Some curricula state the
support for particular expectations. For instance, the programmes of
study for English in England expect pupils to give reasons for their
views on what they read ``with support at the start of year 3 and
increasingly independently by the end of year 4''
(\citeproc{ref-dfe2014english}{Department for Education, 2014}, Lower
key stage 2 section). A pupil who calculates each class's share of a
vote from class sizes that the task supplies has done different work
from a pupil who recognizes unprompted that the class sizes are needed.

Generative AI greatly extends what can be supplied, and people readily
hand cognitive work to an external aid when one is available
(\citeproc{ref-risko2016offloading}{Risko \& Gilbert, 2016}). In a field
experiment with nearly 1,000 high-school students, access to a general
chat interface during mathematics practice raised practice performance
by about 48\%, yet the same students scored about 17\% lower than their
peers on a later examination taken without it, whereas a tutor version
designed to guide the work largely removed the loss
(\citeproc{ref-bastani2025guardrails}{Bastani et al., 2025}). In other
words, a product completed with help and a capability retained without
it can come apart. The concern is wider than whether pupils can evaluate
an AI answer, because AI can supply the work of each cognitive process.
A supplied summary can do the selecting and organizing through which a
pupil would show understanding, as a supplied conclusion can stand in
for reasoning and a supplied design for construction. Understanding
remains worth developing even when accurate summaries are at hand,
because it is what a pupil reasons and builds with, and it is also what
allows a pupil to tell whether a supplied summary is accurate.

Curriculum responses to AI have often added new content, such as AI
competency frameworks for students and frameworks for digital competence
across the school years (e.g., \citeproc{ref-marzano2026digital}{Marzano
et al., 2026}; \citeproc{ref-miao2024ai}{Miao et al., 2024}). A recent
AI literacy framework also expects learners to decide which parts of a
task call for human judgment and to justify accepting, revising, or
rejecting an AI output (\citeproc{ref-oecd2026ailit}{OECD \& European
Commission, 2026}), and a related proposal stages pupils' use of AI by
demonstrated readiness (\citeproc{ref-rowe2026release}{Rowe, 2026}).
These responses concern how learners use AI, whereas the present
argument concerns the goals of the literacies that schooling already
values, whether the support comes from a teacher, a text, a classmate,
or a tool. There are two issues to address for such a purpose: (a) which
recurring questions deserve sustained teaching across subjects, and (b)
how a learning goal can state the pupil's own work so that it can be
taught and observed at different ages.

This article proposes a framework of core literacies for ages 6--13 that
addresses both issues. The framework identifies five \emph{core
literacies}, each defined by a recurring question and the standard of
evidence that makes an answer justified. It crosses them with three
cognitive processes and describes four age bands by what a task supplies
and what pupils must work out or justify. A learning goal names the
knowledge and the pupil's work, and its age band states the support
assumed. Note that knowledge about AI systems is a separate subject.

The rest of this article will first position the argument in two lines
of scholarship and describe the method, then present the framework and
the evidence for its distinctions and age bands, and finally discuss
implications, limitations, and further research.

\section{Knowledge, competences, and support in the
curriculum}\label{knowledge-competences-and-support-in-the-curriculum}

\subsection{Competence frameworks and powerful
knowledge}\label{competence-frameworks-and-powerful-knowledge}

International frameworks describe what learners need as sets of key
competences, which combine knowledge, skills, and attitudes (e.g.,
\citeproc{ref-council2018competences}{Council of the European Union,
2018}). A comparison of such frameworks found broad agreement on which
competences matter (\citeproc{ref-voogt2012frameworks}{Voogt \& Pareja
Roblin, 2012}). The approach has been questioned from two directions.
First, the social realist account of \emph{powerful knowledge} holds
that the curriculum should give all pupils access to specialized
knowledge, which is differentiated from everyday experience and
organized in systematically related concepts, and which enables learners
to move beyond that experience (\citeproc{ref-muller2019powerful}{Muller
\& Young, 2019}; \citeproc{ref-young2013powers}{M. Young \& Muller,
2013}). On this account, a curriculum organized around generic skills
leaves open the knowledge on which the skills depend
(\citeproc{ref-young2008knowledge}{M. F. D. Young, 2008}). Second,
research on expertise indicates that skilled performance rests mainly on
domain-specific knowledge, so that teaching a generic skill apart from
such knowledge tends to be ineffective
(\citeproc{ref-tricot2014generic}{Tricot \& Sweller, 2014}).

Although the two positions appear to be opposed, they can complement
each other. Markwick \& Reiss (\citeproc{ref-markwick2025aims}{2025})
combined the powerful knowledge and aims-based approaches in curricula
designed around global challenges, with school science as their example.
Niemelä (\citeproc{ref-niemela2021crossing}{2021}) likewise argued that
integration across school subjects, when it is designed into the written
curriculum, serves powerful knowledge. The framework proposed here takes
a similar middle position through its definition of a literacy. A
literacy is identified by a recurring question together with the
standard of evidence that gives an answer its authority. It comprises
the knowledge and understanding needed to address the question, the
reasoning needed to justify an answer, and the capacity to construct and
refine a response, and it thereby gives judgment its domain-specific
basis. It is therefore knowledge in use, as international frameworks
describe literacy and competence
(\citeproc{ref-council2018competences}{Council of the European Union,
2018}; \citeproc{ref-oecd2023creative}{OECD, 2023}). It differs from a
generic skill, which is defined without reference to what a claim rests
on. It also differs from a school subject. A literacy is narrower than a
subject, because it leaves aside the facts and procedures that a
syllabus lists for their own sake, and wider, because it follows its
question into everyday settings that no single subject owns.

\subsection{Support and independent
performance}\label{support-and-independent-performance}

A second line of scholarship concerns the relation between assisted and
independent performance. Vygotsky
(\citeproc{ref-vygotsky1978mind}{1978}) distinguished what a child can
do alone from what the child can do with guidance, and treated the
distance between the two as the zone in which instruction operates.
Accounts of scaffolding describe a tutor who takes over the elements of
a task that are beyond the learner, so that the learner can concentrate
on the elements within reach (\citeproc{ref-wood1976tutoring}{Wood et
al., 1976}). Later accounts add that support should be contingent on the
learner's performance, fade over time, and transfer responsibility to
the learner (\citeproc{ref-pearson1983instruction}{Pearson \& Gallagher,
1983}; \citeproc{ref-vandepol2010scaffolding}{{van de Pol et al.},
2010}). Deciding how much help to give is a standing problem of
instruction, called the assistance dilemma
(\citeproc{ref-koedinger2007assistance}{Koedinger \& Aleven, 2007}).

These accounts are mostly applied to teaching episodes. In curriculum
design, an educational objective usually states some content and what
the learner does with it
(\citeproc{ref-krathwohl2002revision}{Krathwohl, 2002}), and Mager
(\citeproc{ref-mager1962objectives}{1962}) added the conditions under
which the performance is shown and its criterion. A performance is
evidence of a capability only together with its conditions (i.e., what
was asked and with what help). A goal that omits the conditions is
therefore incomplete, and a progression can be described by how the
conditions change. Accordingly, the framework treats the division of
work between what is supplied and what the pupil contributes as part of
the statement of a learning goal, and it ties the conditions to the
intellectual work that the goal names. The standard of evidence of a
literacy identifies what a task can supply or leave to the pupil, which
a generic skill, defined without such a standard, cannot specify.

\section{Method}\label{method}

The framework was developed in three steps. First, candidate domains
were drawn from international assessment frameworks and standards and
from a map of research on foundational competencies. For the map, Scopus
and Web of Science were searched for English-language journal articles
and reviews published from 2015 onwards, combining terms for AI or
automation, competencies, and school-age populations. Of 847 unique
records, one reviewer retained 220 at title and abstract level. After
eligibility was narrowed to foundational competencies and seven
exclusions were reinstated, 109 records concerned the development,
teaching, or assessment of such competencies at ages 6--18 (see
Supplementary Material S1). The map served to identify candidate domains
and played no part in setting the age bands. Second, the literacies and
processes were selected by the conditions stated in the next section.
The age range of 6--13 covers primary education and, in most systems,
the entry to lower secondary education, the stage in which schooling is
designed to establish literacy and numeracy as a foundation for later
learning (\citeproc{ref-uis2012isced}{UNESCO Institute for Statistics,
2012}). It is divided into two-year bands, a grain at which some
national curricula also state expectations (e.g.,
\citeproc{ref-dfe2014english}{Department for Education, 2014}). A
learning goal was then written for each literacy or strand and each
process by applying the band's statement of what a task supplies (see
Table 3), and it was revised where a study or that statement indicated a
different division of work. For instance, the goal for sources at 6--7
now states that the task supplies who saw an event and who heard of it,
because the study behind the goal had disclosed this chain
(\citeproc{ref-aboody2022sources}{Aboody et al., 2022}). Third,
developmental and classroom studies were examined against three claims
on which the argument rests. The studies were selected purposively from
the retained records and from targeted searches of developmental
research (see Supplementary Material S1). For each study, the task, the
available help, the pupil's contribution, and the scoring criterion were
recorded. Self-report was distinguished from demonstrated performance
and group products from individual responses, and grades were kept when
ages were unavailable (see Supplementary Material S2 for selected study
comparisons). Observations that fell short of a proposed expectation
were retained and are reported as limits of the proposal.

\section{A framework of core
literacies}\label{a-framework-of-core-literacies}

The framework has three dimensions, each specifying one aspect of the
work that a goal asks of the pupil. The \emph{core literacy} identifies
the knowledge and evidence that the work draws on, the \emph{cognitive
process} identifies the kind of intellectual work, and the \emph{age
band} identifies the pupils for whom a goal is proposed and the support
the goal assumes.

\subsection{Five core literacies}\label{five-core-literacies}

A domain was selected as a core literacy when two conditions held: (a)
its question recurs across school subjects and outside school, and (b)
answering it requires knowledge or reasons that success on a
neighbouring question can leave unresolved. For instance, a reader can
interpret a report and still need to establish whether its author
witnessed the event. Precisely measuring how much two plants differ
leaves the cause of the difference open. Table 1 gives the five
literacies that meet these conditions, each with its guiding question,
what supports a claim within it, and the strands into which its
knowledge divides for older pupils.

\Needspace{362pt}

\small

\begin{longtable}[]{@{}
  >{\raggedright\arraybackslash}p{(\linewidth - 6\tabcolsep) * \real{0.2200}}
  >{\raggedright\arraybackslash}p{(\linewidth - 6\tabcolsep) * \real{0.3000}}
  >{\raggedright\arraybackslash}p{(\linewidth - 6\tabcolsep) * \real{0.2800}}
  >{\raggedright\arraybackslash}p{(\linewidth - 6\tabcolsep) * \real{0.2000}}@{}}
\caption{Five core literacies, each with its guiding question, its
standard of evidence, and its strands from ages 10--11.}\tabularnewline
\toprule\noalign{}
\begin{minipage}[b]{\linewidth}\raggedright
Core literacy
\end{minipage} & \begin{minipage}[b]{\linewidth}\raggedright
Guiding question
\end{minipage} & \begin{minipage}[b]{\linewidth}\raggedright
What supports a claim
\end{minipage} & \begin{minipage}[b]{\linewidth}\raggedright
Strands from ages 10--11
\end{minipage} \\
\midrule\noalign{}
\endfirsthead
\toprule\noalign{}
\begin{minipage}[b]{\linewidth}\raggedright
Core literacy
\end{minipage} & \begin{minipage}[b]{\linewidth}\raggedright
Guiding question
\end{minipage} & \begin{minipage}[b]{\linewidth}\raggedright
What supports a claim
\end{minipage} & \begin{minipage}[b]{\linewidth}\raggedright
Strands from ages 10--11
\end{minipage} \\
\midrule\noalign{}
\endhead
\bottomrule\noalign{}
\endlastfoot
\textbf{Language and communication} & What does this mean, to whom, and
how can it be said well? & The wording, structure, and context of the
text. & Literary texts; informational texts \\
\textbf{Quantitative and data reasoning} & How much, compared with what,
and how surely? & The unit, the reference group, and the observations
that were counted. & Proportions; displays; samples \\
\textbf{Scientific inquiry and explanation} & What explains this, and
how could we tell? & A comparison or investigation that distinguishes
the possible accounts. & Investigations; explanations \\
\textbf{Information and technology use} & Who is in a position to know,
what does their account cover, and what can be passed on? & The source's
access to what it reports, its independence from other sources, and what
the material reveals to those who can see it. & Sources; sharing \\
\textbf{Social, ethical, and civic judgment} & Who is affected, what is
fair, and who has a say? & The justification offered, the voices
included, and the effects on those involved. & Fairness; shared
decisions \\
\end{longtable}

\normalsize

The content of the five follows established assessment frameworks and
standards, which relate content to reading, mathematical, and
investigative practices (\citeproc{ref-ngss2013standards}{NGSS Lead
States, 2013}; \citeproc{ref-philpot2021timss}{Philpot et al., 2021};
\citeproc{ref-vondavier2024pirls}{{von Davier \& Kennedy}, 2024}) and
set out the purposes of source evaluation, sharing, and civic
participation (\citeproc{ref-cosgrove2025digcomp}{Cosgrove \& Cachia,
2025}; \citeproc{ref-schulz2023civic}{Schulz et al., 2023}).

The selection was also compared with the map of research, whose 109
retained records comprised six broad frameworks and six groups of
studies (see Supplementary Table S1). Four groups supply the literacies,
with mathematical and scientific reasoning divided in two because a
numerical relationship and its causal explanation require different
evidence. Critical and creative thinking describe what a pupil does with
knowledge in every literacy, and they enter as cognitive processes.
Self-regulation, agency, and motivation, the largest group, are taken up
below.

The five serve a cross-curricular purpose, and the disciplines exceed
them. For instance, a pupil can correctly attribute two historical
sources and still need to explain why accounts written in different
periods assign an event different significance. Teaching that judgment
requires historical knowledge of continuity, change, and context, which
goes beyond the goals for information and technology use. Teachers can
therefore teach explicitly what gives an answer authority in each
discipline.

\subsection{Three cognitive processes}\label{three-cognitive-processes}

The three processes are distinguished by what the work produces and by
the standard that makes the product good. \emph{Understanding and
representation} produces an account or display of what is given, and its
standard is fidelity (i.e., how accurately the relevant features and
relationships are conveyed). \emph{Reasoning and evidence evaluation}
produces a conclusion with its reasons, and its standard is warrant
(i.e., whether the reasons support the conclusion as far as it is
claimed). \emph{Construction and refinement} produces a response made
for a purpose together with a decision about revision, and its standard
is fitness for that purpose. The processes differ in how much judgment
they call for. Judgment is central to reasoning and evidence evaluation,
which matches the revised Bloom taxonomy's definition of evaluating as
``making judgments based on criteria and standards''
(\citeproc{ref-krathwohl2002revision}{Krathwohl, 2002, p. 215}), and to
refinement, in which the pupil decides what to change or keep.
Understanding calls for substantial judgment when pupils interpret
ambiguous information, identify the essential features, or reconcile two
perspectives, whereas reading a count from a chart with a supplied key
asks mainly for applying a convention. Crossing knowledge with cognitive
processes follows the same taxonomy, which relaxed the requirement of a
strict hierarchy so that its categories can overlap. The processes are
partially ordered. Understanding supports the other two, and work on
either can send a pupil back to reinterpret the situation.

Table 2 illustrates the crossing with a single inquiry, in which a
notice attributes poor growth in a school garden to shade and recommends
moving the plot.

\Needspace{393pt}

\small

\begin{longtable}[]{@{}
  >{\raggedright\arraybackslash}p{(\linewidth - 6\tabcolsep) * \real{0.2200}}
  >{\raggedright\arraybackslash}p{(\linewidth - 6\tabcolsep) * \real{0.2500}}
  >{\raggedright\arraybackslash}p{(\linewidth - 6\tabcolsep) * \real{0.2600}}
  >{\raggedright\arraybackslash}p{(\linewidth - 6\tabcolsep) * \real{0.2700}}@{}}
\caption{Five core literacies and three cognitive processes in one
school garden inquiry.}\tabularnewline
\toprule\noalign{}
\begin{minipage}[b]{\linewidth}\raggedright
Core literacy
\end{minipage} & \begin{minipage}[b]{\linewidth}\raggedright
Understanding and representation
\end{minipage} & \begin{minipage}[b]{\linewidth}\raggedright
Reasoning and evidence evaluation
\end{minipage} & \begin{minipage}[b]{\linewidth}\raggedright
Construction and refinement
\end{minipage} \\
\midrule\noalign{}
\endfirsthead
\toprule\noalign{}
\begin{minipage}[b]{\linewidth}\raggedright
Core literacy
\end{minipage} & \begin{minipage}[b]{\linewidth}\raggedright
Understanding and representation
\end{minipage} & \begin{minipage}[b]{\linewidth}\raggedright
Reasoning and evidence evaluation
\end{minipage} & \begin{minipage}[b]{\linewidth}\raggedright
Construction and refinement
\end{minipage} \\
\midrule\noalign{}
\endhead
\bottomrule\noalign{}
\endlastfoot
\textbf{Language and communication} & Paraphrase what the notice says
about shade. & Which words imply that the writer is certain? & Rewrite
the notice for families. Clarify a phrase a reader misunderstood. \\
\textbf{Quantitative and data reasoning} & Put each plot's measured
growth on a common scale. & Does the claimed difference concern total
growth or growth per plant? & Design a display that lets the class
compare both. Try it with a reader. \\
\textbf{Scientific inquiry and explanation} & Show which plants received
shade and which received extra water. & Can these observations
distinguish the effects of light and water? & Design a comparison.
Adjust it if water still varies with light. \\
\textbf{Information and technology use} & Trace the notice and two
reposts to their original record. & How many independent observations
support the claim? & Prepare an update with a traceable source. Decide
how to correct the reposts. \\
\textbf{Social, ethical, and civic judgment} & Identify which classes
use each plot and when. & Would the proposed move give each class a fair
opportunity to garden? & Negotiate a rota and amend it after hearing
from a class that would lose access. \\
\end{longtable}

\normalsize

\subsection{Self-regulation, agency, and
motivation}\label{self-regulation-agency-and-motivation}

Self-regulation (i.e., planning, monitoring, and adjusting one's work)
and agency (i.e., which goals and decisions the pupil can shape) could
be argued to meet the two selection conditions, since deciding what to
check or restudy recurs across settings and can succeed apart from any
one judgment. The conditions, however, select among the questions that
pupils work on. The five literacies classify those questions and what
warrants an answer, whereas self-regulation and agency describe how
pupils direct and monitor that work, within any literacy and any
process. They are therefore placed outside the five, and motivation is a
separate outcome. Regulation is observed within each literacy by noting
who set the goal and who monitored the work, which is the same
information that a statement of support requires. When regulation is
itself the aim of a lesson, it warrants a learning goal and evidence of
its own.

\subsection{Age bands and learning
goals}\label{age-bands-and-learning-goals}

The framework describes four age bands of two years each. What stays the
same across the bands is the guiding question of each literacy and the
standard of each process. What changes is the division of work. With
age, a task can supply more information but fewer of the connections and
cues, so that pupils take more responsibility for identifying and
coordinating what is relevant, and it asks for a fuller justification. A
young pupil can justify by pointing to a clue or arranging the
materials, and an older pupil is expected to give the reasons in words.
Table 3 states, for each band, what a task typically supplies and what
each process asks of the pupil.

\Needspace{451pt}

\small

\begin{longtable}[]{@{}
  >{\raggedright\arraybackslash}p{(\linewidth - 8\tabcolsep) * \real{0.0800}}
  >{\raggedright\arraybackslash}p{(\linewidth - 8\tabcolsep) * \real{0.2000}}
  >{\raggedright\arraybackslash}p{(\linewidth - 8\tabcolsep) * \real{0.2400}}
  >{\raggedright\arraybackslash}p{(\linewidth - 8\tabcolsep) * \real{0.2400}}
  >{\raggedright\arraybackslash}p{(\linewidth - 8\tabcolsep) * \real{0.2400}}@{}}
\caption{Proposed teaching expectations in four age bands. The second
column states the support a goal typically assumes, and the other
columns apply to every core literacy.}\tabularnewline
\toprule\noalign{}
\begin{minipage}[b]{\linewidth}\raggedright
Ages
\end{minipage} & \begin{minipage}[b]{\linewidth}\raggedright
What the task supplies
\end{minipage} & \begin{minipage}[b]{\linewidth}\raggedright
Understanding and representation
\end{minipage} & \begin{minipage}[b]{\linewidth}\raggedright
Reasoning and evidence evaluation
\end{minipage} & \begin{minipage}[b]{\linewidth}\raggedright
Construction and refinement
\end{minipage} \\
\midrule\noalign{}
\endfirsthead
\toprule\noalign{}
\begin{minipage}[b]{\linewidth}\raggedright
Ages
\end{minipage} & \begin{minipage}[b]{\linewidth}\raggedright
What the task supplies
\end{minipage} & \begin{minipage}[b]{\linewidth}\raggedright
Understanding and representation
\end{minipage} & \begin{minipage}[b]{\linewidth}\raggedright
Reasoning and evidence evaluation
\end{minipage} & \begin{minipage}[b]{\linewidth}\raggedright
Construction and refinement
\end{minipage} \\
\midrule\noalign{}
\endhead
\bottomrule\noalign{}
\endlastfoot
\textbf{6--7} & A familiar situation that shows the relevant
relationship directly. & Show the relevant parts of a familiar situation
and how they are connected. & Choose between two possibilities using a
visible clue or a person's stated preference. & Make something for a
purpose. Change or keep one feature after seeing its effect or hearing a
reply. \\
\textbf{8--9} & Two parts, displays, or accounts, with the key, date, or
viewpoint needed to read them. & Connect two accounts or displays.
Explain the convention or viewpoint needed to read them together. & Use
a relevant difference or repeated consequence to choose between
plausible accounts. & Try out a response for a stated purpose. Use a
specific criterion to clarify or repair it. \\
\textbf{10--11} & Several pieces of information that appear to conflict.
& Coordinate several pieces of information and identify the condition
that gives a claim its meaning. & Reconcile apparently conflicting
claims. Explain which conclusion follows and what remains open. & Use a
stated audience need or criterion to locate a problem. Revise or defend
the choice. \\
\textbf{12--13} & Several sources, settings, or principles whose
connections are left unstated. & Organize information across sources,
viewpoints, or settings and identify the scope of each. & Weigh
converging evidence or competing principles. State how far the
conclusion holds. & Identify what a new audience or constraint requires
before receiving feedback. Adapt the response and explain the
trade-off. \\
\end{longtable}

\normalsize

Support can stand in three relations to the intellectual work that a
goal names. First, it can give access to the task (e.g., a question read
aloud), which leaves the work with the pupil and can continue at any
age. Second, it can supply an input or a cue that the work needs (e.g.,
the passage that bears on a question, the denominator, a competing
cause, the chain of retelling, the person affected, or the cue for a
revision). The pupil then does narrower work, and recognizing that the
input is needed remains unobserved. Third, it can supply the work itself
(e.g., a summary that does the selecting and organizing, a conclusion,
or a design), and the pupil's own understanding, reasoning, or
construction then goes unobserved. Evaluating the supplied work is a
further activity under the same standard of evidence, which can become a
learning goal in its own right. A goal never assumes support of the
third kind. Across the bands, pupils take increasing responsibility for
identifying, obtaining, and coordinating the inputs and cues of the
second kind.

Each learning goal applies one row of Table 3 to one literacy and names
the knowledge and the pupil's work, and the band states the support
typically assumed. Where a goal departs from it, or where support of the
second kind would change the work being taught, the goal carries its own
qualification. The complete set comprises 92 proposed goals, with 11,
15, 33, and 33 across the four bands (see Supplementary Material S3). At
6--7, two processes can form one piece of work. For instance, arranging
one token per vote represents a count and constructs a display in the
same act. From 10--11, the knowledge of each literacy divides into two
or three strands with their own goals (see Table 1), which gives eleven
strands in all. The description therefore becomes finer with age while
the three processes stay the same, as in TIMSS, which uses different
content domains at Grade 4 and Grade 8 and the same cognitive domains at
both (\citeproc{ref-philpot2021timss}{Philpot et al., 2021}). Note that
the goals are proposals for instruction. They correspond to educational
objectives and work like content standards, and they leave open how good
a response must be and at which birthday it is reached. Prior teaching,
language, and access to materials affect what pupils can show, and
pupils of the same age can work toward different goals.

\textbf{An illustration.} Suppose that a notice in the school library
claims that a certain book is more popular in Class A than in Class B,
because eight pupils in A voted for it and only six in B did, where A
has 20 pupils and B has 10. The counts are accurate. The claim leaves
open what ``more popular'' means, and a decision to buy the book would
also depend on whose preferences the votes represent. Table 4 applies
the four bands to this one poll, stating for each band what is supplied,
what the pupil decides, and what would count as evidence.

\Needspace{362pt}

\small

\begin{longtable}[]{@{}
  >{\raggedright\arraybackslash}p{(\linewidth - 4\tabcolsep) * \real{0.1000}}
  >{\raggedright\arraybackslash}p{(\linewidth - 4\tabcolsep) * \real{0.4300}}
  >{\raggedright\arraybackslash}p{(\linewidth - 4\tabcolsep) * \real{0.4700}}@{}}
\caption{One library poll across the four proposed age bands. The pupil
responses are hypothetical.}\tabularnewline
\toprule\noalign{}
\begin{minipage}[b]{\linewidth}\raggedright
Age
\end{minipage} & \begin{minipage}[b]{\linewidth}\raggedright
Materials and the pupil's decision
\end{minipage} & \begin{minipage}[b]{\linewidth}\raggedright
What would count as evidence?
\end{minipage} \\
\midrule\noalign{}
\endfirsthead
\toprule\noalign{}
\begin{minipage}[b]{\linewidth}\raggedright
Age
\end{minipage} & \begin{minipage}[b]{\linewidth}\raggedright
Materials and the pupil's decision
\end{minipage} & \begin{minipage}[b]{\linewidth}\raggedright
What would count as evidence?
\end{minipage} \\
\midrule\noalign{}
\endhead
\bottomrule\noalign{}
\endlastfoot
\textbf{6--7} & Show the two sets of vote tokens. Ask the child to make
a display that shows which group cast more votes for the book. & Pairing
the votes leaves two over in A. The arrangement represents the counts
faithfully. Record whether the pupil or an adult made the pairs. \\
\textbf{8--9} & Show two displays of the same vote counts, with
different picture keys. Ask which display makes the difference look
larger and why. & The pupil uses each key to recover the counts and
explains how the display changes the impression. Ask for the reason
before supplying a hint about the key. \\
\textbf{10--11} & Supply the class sizes. Ask whether the claim holds
for both the number voting for the book and the share of each class who
did. & A had more votes. B had the larger share of its class, 60\%
against 40\%. The pupil can qualify the wording of the claim, then show
counts and shares together for the librarian. \\
\textbf{12--13} & Reveal that the poll reached only the two classes and
some eligible pupils missed it. Ask whether the school should buy the
book and how to hear missing voices. & The pupil limits the claim to its
respondents and proposes a feasible change to the sample or the voting
arrangements. The statistical argument concerns whom the result
represents. The civic argument concerns whose voice enters the
decision. \\
\end{longtable}

\normalsize

The three relations of support can be read in the row for 10--11, where
the judgment is whether the claim holds for both counts and shares.
Reading the question aloud leaves that judgment with the pupil. The
class sizes, or the percentages calculated from them, are inputs. With
either supplied, the pupil still decides which class leads on each
measure, and whether the pupil would have asked for the class sizes is
left unobserved. If an assistant, human or artificial, supplies the
conclusion that A leads by count and B by share, what the pupil can
still show is whether that conclusion is warranted.

\section{Evidence for the framework and its
limits}\label{evidence-for-the-framework-and-its-limits}

The argument rests on three claims that can be examined against existing
studies: (a) that neighbouring kinds of work call for different
evidence, (b) that the proposed age bands are consistent with what
pupils have been observed to do, and (c) that the support available
changes what a performance shows.

\subsection{Different kinds of work call for different
evidence}\label{different-kinds-of-work-call-for-different-evidence}

Table 5 presents seven comparisons, drawn from eight studies, in which
the task and the scoring criterion determine what a response can show.
As a whole, they indicate that fluency and interpretation, a numerical
relationship and its cause, identifying a sound comparison and planning
one, a report and the independence of its sources, and a pupil's own
preference and a justified choice for a group can each be observed
separately.

\Needspace{640pt}

\small

\begin{longtable}[]{@{}
  >{\raggedright\arraybackslash}p{(\linewidth - 4\tabcolsep) * \real{0.1700}}
  >{\raggedright\arraybackslash}p{(\linewidth - 4\tabcolsep) * \real{0.5200}}
  >{\raggedright\arraybackslash}p{(\linewidth - 4\tabcolsep) * \real{0.3100}}@{}}
\caption{Selected studies in which the task determines what a response
can show.}\tabularnewline
\toprule\noalign{}
\begin{minipage}[b]{\linewidth}\raggedright
Distinction
\end{minipage} & \begin{minipage}[b]{\linewidth}\raggedright
Study and task
\end{minipage} & \begin{minipage}[b]{\linewidth}\raggedright
What it supports
\end{minipage} \\
\midrule\noalign{}
\endfirsthead
\toprule\noalign{}
\begin{minipage}[b]{\linewidth}\raggedright
Distinction
\end{minipage} & \begin{minipage}[b]{\linewidth}\raggedright
Study and task
\end{minipage} & \begin{minipage}[b]{\linewidth}\raggedright
What it supports
\end{minipage} \\
\midrule\noalign{}
\endhead
\bottomrule\noalign{}
\endlastfoot
\textbf{Fluency and meaning} & 129 Italian fifth-graders read a passage
aloud under a time limit, with time and errors recorded
(\citeproc{ref-zoccolotti2020specificity}{Zoccolotti et al., 2020}). In
Dutch Grades 3--4, classes taught for four weeks to link textual clues
gained slightly more in standardized comprehension than comparison
classes, without random assignment (\citeproc{ref-bos2016inference}{{Bos
et al.}, 2016}). & Fluency is observed directly in reading aloud.
Interpreting a text requires evidence about meaning, and inference
appears to respond to teaching. \\
\textbf{A numerical relationship and its cause} & 87 children aged 7--10
designed hands-on experiments. Explicit teaching with probe questions
improved controlled comparisons in Grades 3 and 4 but only marginally in
Grade 2, and transfer to more distant tasks improved with age
(\citeproc{ref-chen1999variables}{Chen \& Klahr, 1999, pp. 1109, 1116}).
& Designing a comparison that separates causes is learned as such.
Correct measurement leaves it open. \\
\textbf{Identifying and planning a comparison} & At the second
assessment, 170 Swiss pupils in Grades 5--6 averaged 43\% when choosing
an unconfounded comparison from four sketched set-ups and 25\% when
selecting the levels of four given variables to plan an experiment, and
a confirmatory factor analysis separated the two sub-skills
(\citeproc{ref-peteranderl2020cvs}{Peteranderl \& Edelsbrunner, 2020},
Table 1 and Figure 3). & Identifying a controlled comparison and
planning one with given variables are related but distinguishable
demands. \\
\textbf{A report and the independence of its sources} & Told who had
seen an event and who had only heard of it from a witness, 24 of 30
six-year-olds and 24 of 30 seven-year-olds endorsed the claim traced to
three eyewitnesses over one repeated from a single eyewitness. Across
ages 4--7, 32 of the 76 children who chose that claim gave no
explanation or one that could not be coded
(\citeproc{ref-aboody2022sources}{Aboody et al., 2022}, Experiment 3). &
With the chain of retelling supplied, young children weigh independent
sources. Finding the chain is a separate demand, and so is stating the
reason for a choice. \\
\textbf{A choice within an assigned task} & First- and third-graders
(\emph{N} = 41) recalled ten picture--name pairs and chose which to
restudy. Both grades preferred pairs they had missed and pairs that
carried a reward (\citeproc{ref-lipowski2017restudy}{Lipowski et al.,
2017}, Experiment 1). & Regulation is observable within a task when the
pupil has a choice to make. \\
\textbf{A reported disposition} & In two sixth-grade classes (\emph{N} =
103), the class that read science texts with a chatbot reported higher
intrinsic motivation than a comparison class, controlling for pretest
scores (\citeproc{ref-wang2026motivation}{Wang et al., 2026}). &
Motivation is a separate outcome. Judging an explanation would require a
performance measure. \\
\textbf{Personal preference and a group's choice} & Pupils in Grades 4
and 8 (\emph{N} = 381) chose whom groups should include under norms
about sharing money or wearing a club shirt, and justified their
choices. Eighth-graders more consistently separated their own preference
from the choice they attributed to the group
(\citeproc{ref-killen2013norms}{Killen et al., 2013}). & Social judgment
is shown by the reason a pupil gives, which can differ from the pupil's
own preference. \\
\end{longtable}

\normalsize

The last three rows bear on the place of self-regulation, agency, and
motivation in the framework. In a randomized trial with 371 pupils in
Grades 7--9 who learned with generative AI, perceived usefulness held
under prompts about personal relevance and declined under strategy
prompts, whereas the conditions did not differ detectably in change on a
scored explanation task (\citeproc{ref-futterer2026regulation}{Fütterer
et al., 2026}, Figures 5 and 7). Reported dispositions and demonstrated
performance can therefore move apart, which supports observing
regulation within each literacy and treating motivation as a separate
outcome. Whether pupils' performances distinguish the five literacies
statistically remains an empirical question.

\subsection{Age expectations}\label{age-expectations}

Table 6 pairs each proposed band with an observation at a reported age
or grade and states where the proposal goes beyond it.

\Needspace{483pt}

\small

\begin{longtable}[]{@{}
  >{\raggedright\arraybackslash}p{(\linewidth - 4\tabcolsep) * \real{0.1000}}
  >{\raggedright\arraybackslash}p{(\linewidth - 4\tabcolsep) * \real{0.4500}}
  >{\raggedright\arraybackslash}p{(\linewidth - 4\tabcolsep) * \real{0.4500}}@{}}
\caption{Observed performances and the limits of inference for the
proposed age bands. Grade 7 is retained as reported.}\tabularnewline
\toprule\noalign{}
\begin{minipage}[b]{\linewidth}\raggedright
Proposed band
\end{minipage} & \begin{minipage}[b]{\linewidth}\raggedright
What the study directly observed
\end{minipage} & \begin{minipage}[b]{\linewidth}\raggedright
Where the curriculum proposal extends the evidence
\end{minipage} \\
\midrule\noalign{}
\endfirsthead
\toprule\noalign{}
\begin{minipage}[b]{\linewidth}\raggedright
Proposed band
\end{minipage} & \begin{minipage}[b]{\linewidth}\raggedright
What the study directly observed
\end{minipage} & \begin{minipage}[b]{\linewidth}\raggedright
Where the curriculum proposal extends the evidence
\end{minipage} \\
\midrule\noalign{}
\endhead
\bottomrule\noalign{}
\endlastfoot
\textbf{6--7} & With the chains of retelling supplied and group sizes
equal, six- and seven-year-olds preferred the claim traced to three
eyewitnesses (\citeproc{ref-aboody2022sources}{Aboody et al., 2022},
Experiment 3). First-graders in small groups represented data about
collected items a second time when asked for a different representation
(\citeproc{ref-english2012data}{English, 2012}). & Judging a supplied
chain has direct support at these ages. An individual child's production
and revision of a vote display is a teaching goal, and the group display
leaves individual independence open. \\
\textbf{8--9} & In one class of eight- and nine-year-olds using
spreadsheets in pairs, conversations with peers and the researcher
showed pupils relating features of their graphs to what they knew of the
experiment (\citeproc{ref-ainley2000trend}{Ainley et al., 2000}). &
Connecting a graph to observations has support in paired and guided
work. Recovering equal counts from two different picture keys and
explaining a misleading visual impression is a further demand. \\
\textbf{10--11} & In a probability game, children aged 6, 8, and 10
compared proportions more successfully with continuous than with
countable quantities. With countable units, the 8- and 10-year-olds in
particular attended to the number of target units alone
(\citeproc{ref-jeong2007proportions}{Jeong et al., 2007}). & The
observation supports teaching attention to the whole at about age ten.
Explaining unaided why counts and shares rank two classes differently,
after instruction in fractions, remains a proposed goal. \\
\textbf{12--13} & Of 426 pupils aged 12--13 who evaluated two online
health resources, 19\% questioned the commercial source and justified
this by its commercial bias, and about half did not question it
(\citeproc{ref-kiili2018credibility}{Kiili et al., 2018}). Before
instruction, 45\% of Grade 7 pupils chose a booth that collected
volunteers' answers as the best way to sample a school
(\citeproc{ref-watson2005sampling}{Watson \& Kelly, 2005}, Table 5). &
The first study shows variation within the band on a specified
credibility judgment, and the second a sampling difficulty by grade.
Independently uncovering a common source or redesigning a poll to
include missing voices remains proposed. \\
\end{longtable}

\normalsize

The direct observations concern information use and quantitative
reasoning at particular ages. The grade-specific evidence for social
judgment comes from Grades 4 and 8 in Table 5, and a further study of
ages 12--17 was not reported by age (see Supplementary Material S2). The
progressions for language and for scientific explanation rest mainly on
the international frameworks. The marginal gain in Grade 2 in Table 5 is
one reason why the science goals at 6--7 name the condition to keep
alike. All five literacies await evidence from pupils' responses.
Accordingly, the bands are hypotheses about learning under instruction
(\citeproc{ref-duschl2011progressions}{Duschl et al., 2011}), and
extending an observation to a new task or level of support requires
fresh evidence.

\subsection{Support and independent
performance}\label{support-and-independent-performance-1}

Cross-grade studies of revision illustrate why the conditions of support
belong in a goal. In individual interviews, an adult showed by example
that a text could be changed, said that other children had found the
texts hard to understand, read each text aloud, and asked whether any
part was unclear. Fourth-graders detected a mean of 1.56 of six problems
and sixth-graders 3.71, and they repaired 72\% and 65\%, respectively,
of the problems they had detected (\citeproc{ref-beal1988revision}{Beal,
1988, pp. 6--9}). Note that the repair percentages are conditional on
the problems detected, so that the two rates are not directly
comparable. The difference between the grades lay mainly in detection,
and pupils who located a problem could often repair it, so that
detection and repair need to be observed separately. Recognizing
unprompted that a review is needed was outside the task and remains a
proposed goal. Fifth- and eighth-graders revising persuasive essays also
wrote more persuasive final drafts with a content goal, or a content and
audience goal, than with a general request to revise
(\citeproc{ref-midgette2008revision}{Midgette et al., 2008}). In the
proposed goals for language, a reader's reply therefore shows the
problem at 8--9, a named reader's question is used to locate it at
10--11, and pupils at 12--13 identify what a new audience needs before
feedback arrives.

Studies of AI assistance point in the same direction, although few
concern ages 6--13 (see Supplementary Material S2). In one Grade 7
physics class of 23 pupils, groups alternated access to generative AI
across two tasks, and the teacher-researcher's field notes recorded
uncritical use and little verification during the assisted work
(\citeproc{ref-perdigao2026physics}{Perdigão et al., 2026}, Table 3).
Together with the examination results reported by Bastani et al.
(\citeproc{ref-bastani2025guardrails}{2025}) for older students, this
observation gives teachers a reason to ask each pupil which check the
pupil initiated and to follow assisted work with an unassisted task. It
cannot identify an age at which independent verification emerges.

\section{Discussion and conclusion}\label{discussion-and-conclusion}

This article argued that, when a product can be supplied for almost any
school task, a learning goal should state the intellectual work that
pupils must undertake themselves, the knowledge and evidence on which it
depends, and the support available, and that developing the capacity for
justified judgment is a central aim within that work. The proposed
framework for ages 6--13 gives the argument a curricular form in five
core literacies, three cognitive processes, and four age bands, and it
distinguishes three relations of support to the work that a goal names.

The framework has three implications for curriculum making. First, it
offers a way to hold knowledge and competence together. Because a
literacy is tied to what supports a claim, a goal is met through
knowledge of the matter at hand, and because the five questions recur
across subjects, they can be taught wherever a subject raises them.
Second, it makes the pupil's own work a matter of curriculum design. In
practice, one can start from the understanding, reasoning, or
construction worth learning, decide which inputs and cues the task
supplies, and arrange a later occasion on which the pupil must recognize
unaided what the task requires. Third, the same statement of support
applies to a teacher, a text, a classmate, and an AI system, so that a
curriculum can respond to AI through the goals it already has. With AI,
however, the assistance that a pupil actually received can differ from
the support that a goal specifies and is no longer in the teacher's
control. It therefore has to be established before a performance is read
against the goal.

Several limitations should be acknowledged. First, the argument is a
position on what schooling should secure, and the framework is a
proposal. The selection of the five literacies, their boundaries, the
allocation of goals to age bands, and the support each goal assumes are
design decisions, and no curriculum authority has adopted them. Second,
the evidence is illustrative. The studies were chosen purposively, and
the search that mapped the research field was restricted to records with
an AI-related term and was screened at title and abstract level by one
reviewer. Third, the studies come from different countries, languages,
and school systems, and grade-based results were retained as reported.
Finally, the statistical separability of the literacies and processes,
the timing of the bands, and pupils' transfer across settings were not
tested.

One prediction can be tested directly with the library poll, by
comparing on a later, unfamiliar poll pupils who were given the class
sizes, prompted to look for them, or left to decide whether they matter.
Such a comparison would show whether using a supplied relationship and
recognizing when to seek one predict different outcomes. It would also
be meaningful to collect pupils' responses to tasks written for the 92
goals, so that the separability of the literacies and the order of the
bands can be examined, and to study how teachers adapt the goals to the
subjects and languages of their own curricula. As AI systems supply more
of the visible work of schooling, stating which work remains the pupil's
becomes not only a matter of assessment but also part of saying what a
curriculum is for.

\textbf{Acknowledgement.} This work was supported by a General Research
Fund Grant (17611725) from the Hong Kong Research Grants Council.

\textbf{Conflict of interest.} The authors have no competing interests
to declare that are relevant to the content of this article.

\textbf{Data availability.} The screening record for the 109 retained
records and the study comparisons that support the article are provided
in the supplementary material, which follows the references, and as an
ancillary file of this preprint. The article draws on published studies,
and no participant data were collected.

\textbf{AI use declaration.} During the preparation of this work, the
authors used OpenAI's Codex and Anthropic's Claude to assist with
literature screening, organizing literature notes, writing, and
typesetting. The authors conceptualized the study, drafted and finalized
the manuscript, and reviewed and verified all conclusions, taking full
responsibility for the published content.

\section{References}\label{references}

\small

\protect\phantomsection\label{refs}

\normalsize
\clearpage
\phantomsection\addcontentsline{toc}{section}{Supplementary Material}
{\noindent\raggedright\LARGE\sffamily\bfseries Supplementary Material\par}
\vspace{6pt}
\setcounter{table}{0}
\renewcommand{\thetable}{S\arabic{table}}
\renewcommand{\theHtable}{S\arabic{table}}

\section{S1. Search and screening of research on foundational
competencies}\label{s1.-search-and-screening-of-research-on-foundational-competencies}

The article compares its selection of five core literacies with a map of
research on foundational competencies. This section describes the search
behind that map, the recheck of the retained records, and how the
studies were read. The search serves the article as background. The
accompanying screening record gives the decision, reason, access
obtained, and source locator for each of the 109 retained records.

\textbf{Mapping research on foundational competencies.} We searched
Scopus (744 records exported) and Web of Science Core Collection (486)
on 13 November 2026 through an institutional subscription. Both searches
were filtered to the document types article and review, the English
language, and the publication years 2015--2026. We combined terms for AI
or automation, competencies, and school-age populations. Deduplication
by DOI and title left 847 records. One reviewer screened titles and
abstracts and retained 220 under a broad criterion that admitted any
competency of school-age learners. Eligibility was then narrowed to
foundational competencies. An audit reassessed these 220 against the
narrowed criteria and revisited the exclusions with targeted queries
that combined school-age terms with competency terms (e.g.,
self-regulation, creativity, problem solving, motivation, and digital
skills), reinstating seven. Of the resulting 227 records, 109 met the
revised criteria at title and abstract level. Each retained record was
assigned to one group by its primary competency. The groups combine the
competencies examined in the retrieved studies with those emphasized in
international frameworks.

\textbf{Search strings.} The Scopus search was:

\begin{verbatim}
TITLE-ABS-KEY ( ( "artificial intelligence" OR "generative AI" OR "GenAI" OR "AI era" OR "age of AI" OR "ChatGPT" OR "large language model*" OR automation ) AND ( competenc* OR "21st century skill*" OR "21st-century skill*" OR "future skill*" OR "key skill*" OR "core skill*" OR "transversal skill*" OR "generic skill*" OR "soft skill*" OR "human skill*" OR "core literac*" OR "Learning Compass" ) AND ( child* OR adolescen* OR teen* OR youth OR pupil* OR "primary school*" OR "elementary school*" OR "middle school*" OR "secondary school*" OR "high school*" OR "K-12" OR "K12" OR "basic education" OR schoolchild* ) ) AND PUBYEAR > 2014 AND ( LIMIT-TO ( DOCTYPE , "ar" ) OR LIMIT-TO ( DOCTYPE , "re" ) ) AND ( LIMIT-TO ( LANGUAGE , "English" ) )
\end{verbatim}

The Web of Science Core Collection search was:

\begin{verbatim}
TS=("artificial intelligence" OR "generative AI" OR GenAI OR "AI era" OR "age of AI" OR ChatGPT OR "large language model*" OR automation) AND TS=(competenc* OR "21st century skill*" OR "21st-century skill*" OR "future skill*" OR "key skill*" OR "core skill*" OR "transversal skill*" OR "generic skill*" OR "soft skill*" OR "human skill*" OR "core literac*" OR "Learning Compass") AND TS=(child* OR adolescen* OR teen* OR youth OR pupil* OR "primary school*" OR "elementary school*" OR "middle school*" OR "secondary school*" OR "high school*" OR "K-12" OR K12 OR "basic education" OR schoolchild*) AND DT=(Article OR Review) AND LA=(English) AND PY=(2015-2026)
\end{verbatim}

Eligible research concerned the development, teaching, or assessment of
foundational competencies at ages 6--18. We included relevant work
retrieved without explicit AI framing. The revision excluded AI-specific
knowledge or acceptance as sole outcomes, physical or motor competence,
and subject attainment or foreign-language proficiency alone. Searching
for an AI term in the first place still limits coverage of research on
children's learning. Screening lacked an independent second reviewer and
corpus-wide full-text eligibility checks. We therefore treat the six
categories as a provisional map of the retrieved literature.

\textbf{Selection and recheck.} Tables S2--S4 compare seven reports from
the search, covering the six substantive groups, with seven
complementary developmental studies. The latter came from references and
targeted searches for reading inference, alternative uses, study
choices, information seeking, or group inclusion. Complementary searches
for graphing, proportions, sampling, source credibility, and cross-grade
text revision informed the age proposals. These searches were purposive.
A further complementary study, on identifying and planning controlled
experiments, is reported in Table 5 of the article
(\citeproc{ref-peteranderl2020cvs}{Peteranderl \& Edelsbrunner, 2020}).

In a recheck of the title and abstract of every retained record, we
sought competing curriculum aims, disciplinary knowledge the five might
omit, comparable tasks across ages, and evidence distinguishing
independent decisions from adult or AI assistance. Eight records already
had a substantive use in the first synthesis (seven comparisons and one
eligibility example). Seventy-five supplied background. Of 26 additional
reports prioritized for retrieval, 18 were examined in full, including
author versions. Eight remained available to us only through abstracts
or excerpts. For example, the available account of AI-supported writing
in R1-0434 left open who identified the need for each revision. We drew
no age-specific inference from unverified details. The accompanying
screening record gives the decision, reason, access obtained, and source
locator for each record. The recheck did not include independent
screening by a second reviewer.

\textbf{Reading a study.} We recorded the task, available help, child's
contribution, and scoring criterion. We distinguished self-report from
demonstrated performance and group products from individual responses.
We kept grades when ages were unavailable. Different work across grades
can reflect instruction or task design. For example, Grade 4 pupils
worked on whole-number division with one teacher and Grade 5 pupils
worked on fraction division with another. This comparison illustrates
two lessons and cannot locate an age transition
(\citeproc{ref-hadi2025division}{Hadi et al., 2025, pp. 940--949}).

\textbf{Interpreting counts.} Keyword labels gave 25 primary-only, 67
secondary-only, 11 mixed, and six unspecified records. A nominally
primary review included 17 university studies among 21
(\citeproc{ref-peng2026music}{Peng et al., 2026, Section 5.1}). Two
reports (R1-0579 and R1-0166) described the same school, group sizes,
mean age of 16, and outcome means. Both are bibliographic records, with
potentially overlapping participants. Neither supplied a separate
replication or age anchor.

PIRLS, TIMSS, and science standards relate content to reading,
mathematical, and investigative practices
(\citeproc{ref-ngss2013standards}{NGSS Lead States, 2013};
\citeproc{ref-philpot2021timss}{Philpot et al., 2021};
\citeproc{ref-vondavier2024pirls}{{von Davier \& Kennedy}, 2024}).
DigComp and ICCS clarify the curricular purposes of source evaluation,
sharing, and civic participation
(\citeproc{ref-cosgrove2025digcomp}{Cosgrove \& Cachia, 2025};
\citeproc{ref-schulz2023civic}{Schulz et al., 2023}). The five domains
and the proposed ages are our design decisions.

Table S1 applies the two selection conditions of the article to the six
groups of foundational competencies identified in the search. Counts
describe the literature retrieved. Distinct questions and standards of
evidence justify the curriculum choices.

\small

\begin{longtable}[]{@{}
  >{\raggedright\arraybackslash}p{(\linewidth - 4\tabcolsep) * \real{0.2400}}
  >{\raggedright\arraybackslash}p{(\linewidth - 4\tabcolsep) * \real{0.3200}}
  >{\raggedright\arraybackslash}p{(\linewidth - 4\tabcolsep) * \real{0.4400}}@{}}
\caption{How the six groups map to the core literacies and to processes
that cut across them.}\tabularnewline
\toprule\noalign{}
\begin{minipage}[b]{\linewidth}\raggedright
Foundational competencies in the search (records)
\end{minipage} & \begin{minipage}[b]{\linewidth}\raggedright
Place in the curriculum
\end{minipage} & \begin{minipage}[b]{\linewidth}\raggedright
What a pupil's response can show
\end{minipage} \\
\midrule\noalign{}
\endfirsthead
\toprule\noalign{}
\begin{minipage}[b]{\linewidth}\raggedright
Foundational competencies in the search (records)
\end{minipage} & \begin{minipage}[b]{\linewidth}\raggedright
Place in the curriculum
\end{minipage} & \begin{minipage}[b]{\linewidth}\raggedright
What a pupil's response can show
\end{minipage} \\
\midrule\noalign{}
\endhead
\bottomrule\noalign{}
\endlastfoot
\textbf{Language and communication} (12) & Retain \textbf{language and
communication} as a core literacy. & A pupil who corrects a summary by
pointing to a passage demonstrates interpretation. Reading the passage
aloud provides evidence about fluency. These observations answer
different questions. \\
\textbf{Mathematical and scientific reasoning} (10) & Distinguish
\textbf{quantitative and data reasoning} from \textbf{scientific inquiry
and explanation}. & Two plants can differ by exactly the amount a pupil
calculates. Explaining \emph{why} they differ requires an investigation
that distinguishes fertilizer from sunlight. Correct arithmetic settles
only the first question. \\
\textbf{Critical and creative thinking} (19) & Locate critical judgment
chiefly in \textbf{reasoning and evidence evaluation} and creative work
chiefly in \textbf{construction and refinement}. Both draw on
\textbf{understanding and representation}. & Inferring a rule,
generating an original response, and improving it have different success
criteria. Creating a display can also serve understanding when the goal
is to represent given information faithfully. \\
\textbf{Information and digital competence} (18) & Retain
\textbf{information and technology use} as a core literacy. & Tracing
three reports to one witness changes how much corroboration they offer.
Stating the evidence a pupil was given distinguishes judging a known
source from finding it. \\
\textbf{Self-regulation, agency, and motivation} (28) & Observe
regulation and agency within any domain or process. Treat motivation as
a separate outcome. & A pupil may enjoy a task, monitor an error, or
decide what to check next. Each requires different evidence. Agency
becomes observable when the pupil has a consequential choice. \\
\textbf{Social-emotional, ethical, and civic competence} (16) & Retain
perspective-taking, fairness, rights, and shared decisions in
\textbf{social, ethical, and civic judgment}. & Showing concern for an
excluded classmate and explaining how a rule excludes them are both
educationally important. The civic judgment depends on the reason given
and whose participation the rule permits. \\
\end{longtable}

\normalsize

\emph{Note.} The six groups contain 103 records. Six broad framework
records bring the total to 109. Classifications are provisional and
concern the ages of the search population, 6--18.

Regulation can also be curriculum content in its own right. A Delphi
panel rated units on coping strategies and on regulating emotional
responses as appropriate curriculum content
(\citeproc{ref-dikmen2026way}{Dikmen et al., 2026}, Table 4).

\newpage{}

\section{S2. Selected study
comparisons}\label{s2.-selected-study-comparisons}

Tables S2--S4 give, for each study, the learners, what pupils did and
what help was available, and what the evidence supports for the
framework. ``Database search'' marks a report retained by the search in
S1, and ``Complementary'' marks a study found through references or
targeted searches. The studies behind the proposed age bands are
reported in Table 6 of the article and in its discussion of revision.
Social judgment at older ages is also represented by a game presenting
nine social dilemmas, whose 57 players aged 12--17 justified their
choices aloud and whose results were not reported by age
(\citeproc{ref-zarglayoun2022moral}{Zarglayoun et al., 2022}).

\textbf{Language, quantitative reasoning, and inquiry.} Pointing on a
screen can show which words a pupil connects, where a quantity belongs
on a scale, or which experiment distinguishes two explanations.
Interpreting the response depends on the relationship the task asks the
child to identify.

\small

\begin{longtable}[]{@{}
  >{\raggedright\arraybackslash}p{(\linewidth - 4\tabcolsep) * \real{0.2500}}
  >{\raggedright\arraybackslash}p{(\linewidth - 4\tabcolsep) * \real{0.3700}}
  >{\raggedright\arraybackslash}p{(\linewidth - 4\tabcolsep) * \real{0.3800}}@{}}
\caption{Evidence behind the retained language domain and the
distinction between a numerical relationship and a causal
explanation.}\tabularnewline
\toprule\noalign{}
\begin{minipage}[b]{\linewidth}\raggedright
Source and learners
\end{minipage} & \begin{minipage}[b]{\linewidth}\raggedright
What pupils did and what help was available
\end{minipage} & \begin{minipage}[b]{\linewidth}\raggedright
What the evidence supports for the framework
\end{minipage} \\
\midrule\noalign{}
\endfirsthead
\toprule\noalign{}
\begin{minipage}[b]{\linewidth}\raggedright
Source and learners
\end{minipage} & \begin{minipage}[b]{\linewidth}\raggedright
What pupils did and what help was available
\end{minipage} & \begin{minipage}[b]{\linewidth}\raggedright
What the evidence supports for the framework
\end{minipage} \\
\midrule\noalign{}
\endhead
\bottomrule\noalign{}
\endlastfoot
\textbf{Language.} Database search. Italian fifth-graders, \emph{N} =
129. Zoccolotti et al. (\citeproc{ref-zoccolotti2020specificity}{2020})
(Methods and Table 3). & Pupils read a passage aloud under a time limit.
Researchers recorded time and errors alongside spelling and arithmetic.
& Fluency was observed directly. Interpreting a narrator or correcting a
misleading summary requires evidence about meaning. \\
\textbf{Language.} Complementary. Dutch Grades 3--4, ages 8--12 in the
recruited sample. {Bos et al.} (\citeproc{ref-bos2016inference}{2016})
(Materials and Methods and Results). & Four weeks of instruction linked
textual clues to each other and to prior knowledge. Testing used
alternate forms and a standardized comprehension measure. & The trained
classes gained more in general comprehension, a small effect in a design
without random assignment. This supports teaching inference. The ages
for interpreting viewpoint remain open. \\
\textbf{Quantitative.} Database search. Grades 1--4, \emph{N} = 459 in
Study 1. Nelwan et al. (\citeproc{ref-nelwan2022working}{2022}) (Study
1, Table 1). & An adult read the numeral and entered the child's
indicated position. Two practice endpoints received feedback. The 26
test trials received none. & Older grades placed numbers more linearly.
Pointing preserved the child's numerical decision. The comparison was
cross-sectional. \\
\textbf{Quantitative.} Database search. Gifted sixth-graders aged
11--13, \emph{N} = 30 in two groups of 15. Gürefe et al.
(\citeproc{ref-gurefe2025modeling}{2025}) (secs. 2.3 and 2.5). & Pupils
solved modelling problems in teams. Researchers used AI to prepare
videos for the experimental group. Both groups rated their own
competence before and after instruction. & The gains describe perceived
competence. A model the pupil constructs and explains would provide
evidence about mathematical choices. \\
\textbf{Scientific.} Complementary. Ages 7--10, \emph{N} = 87. Chen \&
Klahr (\citeproc{ref-chen1999variables}{1999}) (hands-on study,
procedure and transfer phases). & Children designed physical experiments
and interpreted results. Groups differed in explicit teaching and
probing questions. Transfer tasks changed the apparatus or problem. &
Teaching with probes improved controlled comparisons. Transfer varied
with age and distance from the taught task. \\
\end{longtable}

\normalsize

\newpage{}

\textbf{Critical and creative thinking and information use.} A child may
build the missing figure in an analogy by following a uniquely
determined rule, or use the same materials to develop several suitable
designs. The scoring criterion determines what the product can show.

\small

\begin{longtable}[]{@{}
  >{\raggedright\arraybackslash}p{(\linewidth - 4\tabcolsep) * \real{0.2500}}
  >{\raggedright\arraybackslash}p{(\linewidth - 4\tabcolsep) * \real{0.3700}}
  >{\raggedright\arraybackslash}p{(\linewidth - 4\tabcolsep) * \real{0.3800}}@{}}
\caption{How a task can reveal reasoning, originality, or use of
sources.}\tabularnewline
\toprule\noalign{}
\begin{minipage}[b]{\linewidth}\raggedright
Source and learners
\end{minipage} & \begin{minipage}[b]{\linewidth}\raggedright
What pupils did and what help was available
\end{minipage} & \begin{minipage}[b]{\linewidth}\raggedright
What the evidence supports for the framework
\end{minipage} \\
\midrule\noalign{}
\endfirsthead
\toprule\noalign{}
\begin{minipage}[b]{\linewidth}\raggedright
Source and learners
\end{minipage} & \begin{minipage}[b]{\linewidth}\raggedright
What pupils did and what help was available
\end{minipage} & \begin{minipage}[b]{\linewidth}\raggedright
What the evidence supports for the framework
\end{minipage} \\
\midrule\noalign{}
\endhead
\bottomrule\noalign{}
\endlastfoot
\textbf{Reasoning.} Database search. Ages 8--12, with and without
learning difficulties, \emph{N} = 138. {Monte-Tablada et al.}
(\citeproc{ref-montetablada2026analogies}{2026}) (secs. 2.2--3). &
Examiners gave graduated prompts during training. Pupils completed
parallel 15-item analogy tests under general instructions. & Trained
pupils improved more on independently completed analogies. Constructing
the missing figure demonstrated inference of a specified
relationship. \\
\textbf{Creative production.} Complementary. Ages 9--12, \emph{N} = 70.
{van Dijk et al.} (\citeproc{ref-vandijk2020cues}{2020}) (Method,
Results and Discussion). & Pupils generated alternative uses for objects
in the presence of more or fewer cues. Scoring covered fluency,
flexibility, and sample-relative originality. & Idea counts were
similar. With fewer cues, originality was higher after adjustment for
fluency and flexibility. Revision was outside the task. \\
\textbf{Source evaluation.} Complementary. Six- and seven-year-olds
within a study of ages 4--7. Aboody et al.
(\citeproc{ref-aboody2022sources}{2022}) (Experiment 3). & Children saw
who witnessed an event and who heard it retold. Informant groups were
equal in size. Each child chose a report. & At ages six and seven,
children preferred three witnesses over three retellings from one
witness. The task disclosed the chain. \\
\textbf{Source use and integration.} Database search. Grade 6, \emph{N}
= 52. Lee et al. (\citeproc{ref-lee2024sourcing}{2024}) (publisher's
Methods and Results excerpts and Table 2 summary). & Both groups
received six multimodal texts. One organizer prompted source details and
claims, the other summaries. & The sourcing organizer improved
integration. The difference in linking sources to content was
nonsignificant. Independent searching was outside the task. \\
\end{longtable}

\normalsize

PISA elicits diverse or original ideas and asks 15-year-olds to evaluate
and improve ideas. Originality matters when a task calls for it. A pupil
can also refine a conventional design so it serves its reader better
(\citeproc{ref-oecd2023creative}{OECD, 2023, Chapter 4}).

\newpage{}

\textbf{Agency, motivation, and social judgment.} The largest group of
foundational competencies in the search brings together willingness to
engage, monitoring one's work, and having a decision to make. These
matter across all five core literacies. A distinct civic question arises
when a pupil must justify a decision to the people who bear its
consequences.

\small

\begin{longtable}[]{@{}
  >{\raggedright\arraybackslash}p{(\linewidth - 4\tabcolsep) * \real{0.2500}}
  >{\raggedright\arraybackslash}p{(\linewidth - 4\tabcolsep) * \real{0.3700}}
  >{\raggedright\arraybackslash}p{(\linewidth - 4\tabcolsep) * \real{0.3800}}@{}}
\caption{Different observations for a reported disposition, an exercised
choice, and a judgment about others.}\tabularnewline
\toprule\noalign{}
\begin{minipage}[b]{\linewidth}\raggedright
Source and learners
\end{minipage} & \begin{minipage}[b]{\linewidth}\raggedright
What pupils did and what help was available
\end{minipage} & \begin{minipage}[b]{\linewidth}\raggedright
What the evidence supports for the framework
\end{minipage} \\
\midrule\noalign{}
\endfirsthead
\toprule\noalign{}
\begin{minipage}[b]{\linewidth}\raggedright
Source and learners
\end{minipage} & \begin{minipage}[b]{\linewidth}\raggedright
What pupils did and what help was available
\end{minipage} & \begin{minipage}[b]{\linewidth}\raggedright
What the evidence supports for the framework
\end{minipage} \\
\midrule\noalign{}
\endhead
\bottomrule\noalign{}
\endlastfoot
\textbf{Motivation.} Database search. Two sixth-grade classes, ages
11--12, \emph{N} = 103. Wang et al.
(\citeproc{ref-wang2026motivation}{2026}) (secs. 3--4, Tables 6 and 9).
& One class read science texts in groups using shared tablets and a
chatbot. A comparison class followed conventional reading activities.
Both rated intrinsic motivation. & Post-intervention motivation was
higher in the assisted class, controlling for pretest scores. Evaluating
an explanation or choosing what to check would require a performance
measure. \\
\textbf{Self-regulation.} Complementary. Grades 1 and 3, mean ages 7
years 3 months and 9 years 3 months. Lipowski et al.
(\citeproc{ref-lipowski2017restudy}{2017}) (Experiment 1, \emph{N} =
41). & Children recalled ten picture--name pairs, then chose pairs to
restudy. The researcher assigned sticker rewards to some pairs. & Both
grades preferentially restudied missed and rewarded pairs, and the
preference for rewarded pairs was stronger in Grade 3. The pupil chose
what to revisit within an externally assigned task. \\
\textbf{Agency in information seeking.} Complementary. Five experiments,
ages 4--12, \emph{N} = 521 children in total. Molinaro et al.
(\citeproc{ref-molinaro2023motives}{2023}) (information-seeking task and
experiments 1--2). & In a fishing game children chose which pond to
learn about. Conditions varied uncertainty, possible good news, and the
opportunity to act on information. & The opportunity to use information
affected choices. Pupils exercised agency within an assigned goal.
Self-set goals require separate evidence. \\
\textbf{Perspective-taking and concern.} Database search. One
second-grade class, \emph{N} = 24. Nedeva
(\citeproc{ref-nedeva2026empathy}{2026}) (procedure and Table 1). & The
class watched three performances and discussed the characters. Adults
observed reactions and helpfulness. There was no comparison class. &
Observer-rated empathy rose across sessions. Justifying inclusion or
changing a rule would provide different evidence. \\
\textbf{Fairness and shared decisions.} Complementary. Grades 4 and 8,
mean ages 9.8 and 13.6, \emph{N} = 381. Killen et al.
(\citeproc{ref-killen2013norms}{2013}) (Design and Assessments and
Procedure). & Pupils chose whom to include in illustrated groups with
rules on sharing money or wearing a group shirt. They justified their
choices in interviews (Grade 4) or surveys (Grade 8). & Pupils
distinguished sharing obligations from conventions. Eighth-graders more
consistently separated personal preference from the choice they
attributed to the group. Response format varied by grade. \\
\end{longtable}

\normalsize

\textbf{Studies of AI assistance.} In one Portuguese Grade 7 physics
class of 23 pupils, groups alternated AI access across two astronomy
tasks, and the teacher-researcher's field notes recorded uncritical use
and little verification during the assisted work
(\citeproc{ref-perdigao2026physics}{Perdigão et al., 2026, Section 4}
and Table 3). In AI-supported picture-book writing, higher- and
lower-scoring cases also differed in how pupils negotiated suggested
changes. Those cases were selected by the quality of the completed work
and included pupils beyond age 13 (\citeproc{ref-zhang2026writing}{Z.
Zhang et al., 2026, Sections 4--5}). Independent performance can also be
examined early. After individualized AI-delivered dialogue,
first-graders aged 6--7 were reported to ask more valid questions
unaided than pupils who had whole-class discussion, adjusting for
baseline, with several instructional features varying together. This
account relies on the publisher's abstract and excerpts
(\citeproc{ref-zhang2026dialogic}{N. Zhang et al., 2026}).

\section{S3. Proposed learning goals across the five core
literacies}\label{s3.-proposed-learning-goals-across-the-five-core-literacies}

Each row gives teaching goals for one age band within a core literacy or
one of its strands. At ages 6--7 an italic entry identifies a goal
shared by two processes. These are 92 proposals for instruction. Each
band assumes the support stated in Table 3 of the article, and a goal
says what the task supplies or what the pupil must identify where that
changes the work being taught. Goals for understanding and
representation build the understanding on which the other processes
draw, and some of them (e.g., reading a count with a supplied key) call
for little judgment. At 12--13, a construction and refinement goal may
name the new audience or constraint (e.g., a correction or an
objection). Identifying what it requires, before any feedback on the
response, is the pupil's part, and the pupil explains what the response
keeps, what it changes, and which competing consideration decided it.
The observed performances and the limits on age-specific claims are
reported in the article.

\newpage{}

\subsection{Language and
communication}\label{language-and-communication}

\small

\begin{longtable}[]{@{}
  >{\raggedright\arraybackslash}p{(\linewidth - 6\tabcolsep) * \real{0.1700}}
  >{\raggedright\arraybackslash}p{(\linewidth - 6\tabcolsep) * \real{0.2700}}
  >{\raggedright\arraybackslash}p{(\linewidth - 6\tabcolsep) * \real{0.2800}}
  >{\raggedright\arraybackslash}p{(\linewidth - 6\tabcolsep) * \real{0.2800}}@{}}
\caption{Proposed learning goals in language and
communication.}\tabularnewline
\toprule\noalign{}
\begin{minipage}[b]{\linewidth}\raggedright
Age or strand and age
\end{minipage} & \begin{minipage}[b]{\linewidth}\raggedright
Understanding and representation
\end{minipage} & \begin{minipage}[b]{\linewidth}\raggedright
Reasoning and evidence evaluation
\end{minipage} & \begin{minipage}[b]{\linewidth}\raggedright
Construction and refinement
\end{minipage} \\
\midrule\noalign{}
\endfirsthead
\toprule\noalign{}
\begin{minipage}[b]{\linewidth}\raggedright
Age or strand and age
\end{minipage} & \begin{minipage}[b]{\linewidth}\raggedright
Understanding and representation
\end{minipage} & \begin{minipage}[b]{\linewidth}\raggedright
Reasoning and evidence evaluation
\end{minipage} & \begin{minipage}[b]{\linewidth}\raggedright
Construction and refinement
\end{minipage} \\
\midrule\noalign{}
\endhead
\bottomrule\noalign{}
\endlastfoot
\textbf{6--7} & Reconstruct the order of events in a short story heard
aloud and identify who did what. & Use a character's words or actions to
explain a feeling or need that the story leaves unstated. & Compose two
different endings that fit a story. Choose one for a listener, give a
reason from the story, and keep or change it after the listener
replies. \\
\textbf{8--9} & Connect two scenes to show how a character's belief
changed and what changed it. & Compare two readings of a character's
motive and support one with a detail from the text. & Write a short
description for a reader, and make an ambiguous word clear when a reader
takes it another way. \\
Literary texts \textbf{10--11} & Summarize a short story around its
turning point and show which earlier details prepare it. & Check
competing interpretations against a passage. Identify the wording that
supports each and what stays open. & Retell a story briefly for a
particular listener, keeping what its turning point needs. Revise or
defend what was left out when the listener asks about it. \\
Literary texts \textbf{12--13} & Reconstruct an event from two
narrators' accounts, separating what each observed from what each
inferred. & Weigh two interpretations of a disputed moment using both
accounts, and state what remains ambiguous. & Retell an account in
another narrator's voice, keeping the shared events and staying within
what that narrator could know. Say what the new voice had to leave out
and why. \\
Informational texts \textbf{10--11} & Compare an informational text with
a story on the same subject and identify what each offers a reader. &
Judge whether a summary keeps what a text says, separating what the text
states from what the summary adds or changes. & Recommend a work to a
named reader. Use a question from that reader to locate and clarify a
detail. \\
Informational texts \textbf{12--13} & Outline two persuasive texts on
one issue by their positions, their reasons, and the words that show
each writer's stance. & Compare two texts on one issue and judge how
each writer's choice of words shapes a reader's impression. & Recast an
appeal for a new audience. Before receiving feedback, identify what that
audience needs changed and justify what should stay. \\
\end{longtable}

\normalsize

\newpage{}

\subsection{Quantitative and data
reasoning}\label{quantitative-and-data-reasoning}

\small

\begin{longtable}[]{@{}
  >{\raggedright\arraybackslash}p{(\linewidth - 6\tabcolsep) * \real{0.1700}}
  >{\raggedright\arraybackslash}p{(\linewidth - 6\tabcolsep) * \real{0.2700}}
  >{\raggedright\arraybackslash}p{(\linewidth - 6\tabcolsep) * \real{0.2800}}
  >{\raggedright\arraybackslash}p{(\linewidth - 6\tabcolsep) * \real{0.2800}}@{}}
\caption{Proposed learning goals in quantitative and data
reasoning.}\tabularnewline
\toprule\noalign{}
\begin{minipage}[b]{\linewidth}\raggedright
Age or strand and age
\end{minipage} & \begin{minipage}[b]{\linewidth}\raggedright
Understanding and representation
\end{minipage} & \begin{minipage}[b]{\linewidth}\raggedright
Reasoning and evidence evaluation
\end{minipage} & \begin{minipage}[b]{\linewidth}\raggedright
Construction and refinement
\end{minipage} \\
\midrule\noalign{}
\endfirsthead
\toprule\noalign{}
\begin{minipage}[b]{\linewidth}\raggedright
Age or strand and age
\end{minipage} & \begin{minipage}[b]{\linewidth}\raggedright
Understanding and representation
\end{minipage} & \begin{minipage}[b]{\linewidth}\raggedright
Reasoning and evidence evaluation
\end{minipage} & \begin{minipage}[b]{\linewidth}\raggedright
Construction and refinement
\end{minipage} \\
\midrule\noalign{}
\endhead
\bottomrule\noalign{}
\endlastfoot
\textbf{6--7} & \emph{One goal with construction and refinement at this
age.} & Distinguish the larger of two counts from the difference between
them. & Make a display with one mark for each case, from which a reader
can see which group is larger and by how many. Adjust it when a reader
cannot tell. \\
\textbf{8--9} & Read a count from a picture chart using its key and show
the same quantity on another scale. & Compare two displays of the same
data and explain which feature makes a difference look larger. & Make a
chart from tallies and label it so a reader knows the unit and what was
counted. Change a label, or show that it already says so, when a reader
mistakes what the numbers count. \\
Proportions \textbf{10--11} & Given each group's count and total,
express each group's share as a fraction of its own total and compare
shares on a common scale. & With the totals supplied, explain how one
group can have the larger count and another the larger share, and decide
which comparison a claim needs. & Present counts and shares so a reader
can use the one that fits each decision. Revise or defend the
presentation when a total changes. \\
Proportions \textbf{12--13} & Identify the starting amount of a change,
and express the change as a difference and as a percentage of that
amount. & Explain how one group can show the larger difference and
another the larger percentage change. Decide which a claim needs, and
ask for the starting amounts when they are not given. & Report a change
so a reader can see its size and its base. Revise or defend the report
when the reader's decision changes. \\
\pagebreak
Displays \textbf{10--11} & Read a display of many values to describe
where most values lie and how far they spread. & Judge a claim about
what is typical in a group against the whole display, including values
far from the rest. & Make a display that shows both what is typical and
how the values vary. Revise it when a reader misses one of the two. \\
Displays \textbf{12--13} & Compare two groups' displays on a common
scale, describing where each group's values centre and how far they
spread. & Judge whether a difference between two groups is large beside
the variation within each. & Display two groups so a reader can see both
their difference and their overlap. Before showing it, identify a
conclusion a reader might draw that it does not support, and adapt the
display or explain why it stands. \\
Samples \textbf{10--11} & Identify who was asked in a survey and which
members of the group were left out. & Judge a claim about a whole group
that rests on the people who happened to be asked, and say whose answers
could change it. & Plan whom to ask so that the different parts of a
group are included. Revise the plan when a missing part is pointed
out. \\
Samples \textbf{12--13} & Distinguish the people who answered a survey
from those invited and from the population it is meant to describe. &
Use who was invited and who answered to judge how far a result can be
generalized. & Plan a survey that gives each part of a population a
chance of selection. Before the plan is used, check which groups it
would miss and adapt it. \\
\end{longtable}

\normalsize

\newpage{}

\subsection{Scientific inquiry and
explanation}\label{scientific-inquiry-and-explanation}

\small

\begin{longtable}[]{@{}
  >{\raggedright\arraybackslash}p{(\linewidth - 6\tabcolsep) * \real{0.1700}}
  >{\raggedright\arraybackslash}p{(\linewidth - 6\tabcolsep) * \real{0.2700}}
  >{\raggedright\arraybackslash}p{(\linewidth - 6\tabcolsep) * \real{0.2800}}
  >{\raggedright\arraybackslash}p{(\linewidth - 6\tabcolsep) * \real{0.2800}}@{}}
\caption{Proposed learning goals in scientific inquiry and
explanation.}\tabularnewline
\toprule\noalign{}
\begin{minipage}[b]{\linewidth}\raggedright
Age or strand and age
\end{minipage} & \begin{minipage}[b]{\linewidth}\raggedright
Understanding and representation
\end{minipage} & \begin{minipage}[b]{\linewidth}\raggedright
Reasoning and evidence evaluation
\end{minipage} & \begin{minipage}[b]{\linewidth}\raggedright
Construction and refinement
\end{minipage} \\
\midrule\noalign{}
\endfirsthead
\toprule\noalign{}
\begin{minipage}[b]{\linewidth}\raggedright
Age or strand and age
\end{minipage} & \begin{minipage}[b]{\linewidth}\raggedright
Understanding and representation
\end{minipage} & \begin{minipage}[b]{\linewidth}\raggedright
Reasoning and evidence evaluation
\end{minipage} & \begin{minipage}[b]{\linewidth}\raggedright
Construction and refinement
\end{minipage} \\
\midrule\noalign{}
\endhead
\bottomrule\noalign{}
\endlastfoot
\textbf{6--7} & \emph{One goal with reasoning and evidence evaluation at
this age.} & Describe what each case received, and when two conditions
differ together, name the second as another possible reason for a
difference. & Set up a comparison that differs in the condition under
study and keeps alike another condition that the task names. Change or
keep the set-up when asked whether that condition is alike. \\
\textbf{8--9} & Organize a record in time order and distinguish a
measurement from a prediction. & Compare two investigations of one
question, find the one in which a second condition also changed, and
explain why that makes its result harder to interpret. & Plan a fair
comparison with several cases, and repair or defend it when a partner
checks a second condition. \\
Investigations \textbf{10--11} & Describe an investigation by what was
changed, what was kept alike, and what was measured. & Judge whether a
planned comparison can separate two possible causes that the task names,
and say which result would leave the question open. & Identify from an
investigation's record a second possible cause of its result. Design a
follow-up that separates the two causes and say which result would
weaken the preferred explanation. \\
Investigations \textbf{12--13} & Organize repeated observations by
treatment and setting so that comparisons can be made within each
setting. & Judge how far a set of repeated cases supports a result,
given how many there were and how alike they were treated. & Plan a
feasible repeat with several cases and a common measurement time, and
explain how its results could qualify the claim. Say what the plan gives
up to stay feasible. \\
Explanations \textbf{10--11} & Represent a change from starting and
final measurements and separate the measured difference from its
proposed cause. & Explain how a correct numerical comparison can support
more than one causal account, proposing a second account when the task
gives only one. & Write an explanation that states the observation, the
proposed cause, and one other cause still possible. Revise it when a new
observation strengthens or weakens one of them. \\
Explanations \textbf{12--13} & Show an explanation as a chain from cause
to result, marking which links were observed and which are assumed. &
Compare an effect within each of two settings and judge whether the
observations support the same effect in both. & Revise an explanation so
that it states where it holds, and say what observation would extend or
limit it. \\
\end{longtable}

\normalsize

\newpage{}

\subsection{Information and technology
use}\label{information-and-technology-use}

\small

\begin{longtable}[]{@{}
  >{\raggedright\arraybackslash}p{(\linewidth - 6\tabcolsep) * \real{0.1700}}
  >{\raggedright\arraybackslash}p{(\linewidth - 6\tabcolsep) * \real{0.2700}}
  >{\raggedright\arraybackslash}p{(\linewidth - 6\tabcolsep) * \real{0.2800}}
  >{\raggedright\arraybackslash}p{(\linewidth - 6\tabcolsep) * \real{0.2800}}@{}}
\caption{Proposed learning goals in information and technology
use.}\tabularnewline
\toprule\noalign{}
\begin{minipage}[b]{\linewidth}\raggedright
Age or strand and age
\end{minipage} & \begin{minipage}[b]{\linewidth}\raggedright
Understanding and representation
\end{minipage} & \begin{minipage}[b]{\linewidth}\raggedright
Reasoning and evidence evaluation
\end{minipage} & \begin{minipage}[b]{\linewidth}\raggedright
Construction and refinement
\end{minipage} \\
\midrule\noalign{}
\endfirsthead
\toprule\noalign{}
\begin{minipage}[b]{\linewidth}\raggedright
Age or strand and age
\end{minipage} & \begin{minipage}[b]{\linewidth}\raggedright
Understanding and representation
\end{minipage} & \begin{minipage}[b]{\linewidth}\raggedright
Reasoning and evidence evaluation
\end{minipage} & \begin{minipage}[b]{\linewidth}\raggedright
Construction and refinement
\end{minipage} \\
\midrule\noalign{}
\endhead
\bottomrule\noalign{}
\endlastfoot
\textbf{6--7} & \emph{One goal with reasoning and evidence evaluation at
this age.} & Told who saw an event and who heard about it from whom,
show where each report came from, and choose the claim that several
witnesses support independently over one that several people repeat from
a single witness. & Compose a short update that states what was seen, by
whom, and when. Add a detail, or point to the part that already gives
it, when a listener asks. \\
\textbf{8--9} & Trace a repeated message to its original author and
date, and place the reports in order. & Use a caption or date to judge
what a picture can show about the present. & Write a dated message that
points to its source, and revise the affected detail when a later notice
changes it. \\
Sources \textbf{10--11} & Given several messages and the original
source, recognize which messages copy that source despite different
wording, and locate what the original source names. & Compare a summary
with its original source and identify which part can be verified and
which needs checking. & Write an update limited to what the source
establishes, and say what remains unknown. When a reader questions a
statement, show where the source supports it or revise it. \\
Sources \textbf{12--13} & Trace apparently separate reports to a common
source and locate an independent observation. & Judge which part of a
claim the observations support. Choose and justify a further check
before the teacher or tool suggests one. & Reconcile several reports in
an update that says which report each claim rests on. When one report is
corrected, identify the claims that rested on it, revise them, and state
what remains uncertain. \\
Sharing \textbf{10--11} & Identify what a piece of material reveals
about a person and who would be able to see it once shared. & Judge
whether material is ready to share by checking what it reveals about
people and whether its source is given. & Prepare material for sharing
by protecting identifying details and naming its source. Revise or
defend it when a person it shows asks for a change. \\
Sharing \textbf{12--13} & Trace how shared material can travel beyond
its first audience and what stays attached to it. & Weigh what readers
need against what the material reveals, and decide what to share with
each audience and in what form. & Correct material already shared so
that people who saw the first version learn of the change. \\
\end{longtable}

\normalsize

\newpage{}

\subsection{Social, ethical, and civic
judgment}\label{social-ethical-and-civic-judgment}

\small

\begin{longtable}[]{@{}
  >{\raggedright\arraybackslash}p{(\linewidth - 6\tabcolsep) * \real{0.1700}}
  >{\raggedright\arraybackslash}p{(\linewidth - 6\tabcolsep) * \real{0.2700}}
  >{\raggedright\arraybackslash}p{(\linewidth - 6\tabcolsep) * \real{0.2800}}
  >{\raggedright\arraybackslash}p{(\linewidth - 6\tabcolsep) * \real{0.2800}}@{}}
\caption{Proposed learning goals in social, ethical, and civic
judgment.}\tabularnewline
\toprule\noalign{}
\begin{minipage}[b]{\linewidth}\raggedright
Age or strand and age
\end{minipage} & \begin{minipage}[b]{\linewidth}\raggedright
Understanding and representation
\end{minipage} & \begin{minipage}[b]{\linewidth}\raggedright
Reasoning and evidence evaluation
\end{minipage} & \begin{minipage}[b]{\linewidth}\raggedright
Construction and refinement
\end{minipage} \\
\midrule\noalign{}
\endfirsthead
\toprule\noalign{}
\begin{minipage}[b]{\linewidth}\raggedright
Age or strand and age
\end{minipage} & \begin{minipage}[b]{\linewidth}\raggedright
Understanding and representation
\end{minipage} & \begin{minipage}[b]{\linewidth}\raggedright
Reasoning and evidence evaluation
\end{minipage} & \begin{minipage}[b]{\linewidth}\raggedright
Construction and refinement
\end{minipage} \\
\midrule\noalign{}
\endhead
\bottomrule\noalign{}
\endlastfoot
\textbf{6--7} & Describe a peer's situation, name a possible feeling,
and identify a question that would check it. & \emph{One goal with
construction and refinement at this age.} & Judge from a peer's stated
preference which role would suit, agree on it, and adjust an offer when
the first is declined. \\
\textbf{8--9} & Retell a disagreement so that each person would
recognize their own account. & Compare two rules by their repeated
outcomes and explain whom each tends to include or leave out. & Try a
shared rule, hear how it affected someone left out, and change it or
show that it includes that person. \\
Fairness \textbf{10--11} & Relate people's duties to a schedule to show
who can actually take part. & Judge a claim of equal access by
separating being allowed from being able, and name whom an alternative
costs. & Propose an arrangement and revise or defend a provision after
hearing an affected person's objection. \\
Fairness \textbf{12--13} & Set out the interests of each group an
arrangement affects, including a group with no one present to speak for
it. & Weigh two principles of fairness, such as equal shares and greater
need, and say which fits a case and what it costs. & Design an
arrangement that states the principle it follows, and revise or defend
it when a different principle is put forward. \\
Shared decisions \textbf{10--11} & Describe how a group decision was
made: who proposed, who was asked, and how the choice was settled. &
Compare two ways of deciding, such as a vote and taking turns to choose,
and separate having a say from having one's choice adopted. & Propose a
way for a group to decide, and adjust it on learning that someone
affected could not take part. \\
Shared decisions \textbf{12--13} & Identify who decides a rule, who
experiences its effects, and a perspective the task has not already
named. & Weigh majority support against the circumstances of people the
vote missed, and say what it leaves open. & Amend a rule to meet an
objection, saying how those affected are heard, whom it helps, and who
bears a cost. \\
\end{longtable}

\normalsize

\end{document}